\documentclass[10pt, conference, letterpaper]{IEEEtran}
\IEEEoverridecommandlockouts

\usepackage{cite}
\usepackage{amsmath,amssymb,amsfonts}
\usepackage{algorithm}
\usepackage{algorithmic}
\usepackage{graphicx}
\usepackage{textcomp}
\usepackage{xcolor}
\usepackage{subfig}
\usepackage{booktabs}
\usepackage{hyperref}
\def\BibTeX{{\rm B\kern-.05em{\sc i\kern-.025em b}\kern-.08em
    T\kern-.1667em\lower.7ex\hbox{E}\kern-.125emX}}
\usepackage{multirow}
\usepackage{makecell}
\usepackage{amsthm}
\theoremstyle{plain}
\newtheorem{theorem}{Theorem}
\newtheorem{proposition}{Proposition}
\newtheorem{lemma}{Lemma}

\newtheorem{assumption}{Assumption}

\begin{document}

\title{Delay-Aware Online Distillation Scheduling for Continual Adaptation of Edge LLMs\\
}

\author{
\IEEEauthorblockN{Wenhao Yuan$^{\spadesuit}$, Chenchen Lin$^{\spadesuit}$, Jian Chen$^{\spadesuit}$, Jinfeng Xu$^{\heartsuit}$, Shuo Yang$^{\spadesuit}$, Zewei Liu$^{\spadesuit}$, Edith Cheuk Han Ngai$^{\spadesuit, *}$} \thanks{$^*$Corresponding Author}
\IEEEauthorblockA{$^{\spadesuit}$ The University of Hong Kong \\
$^{\heartsuit}$ The University of British Columbia 
}
}

\maketitle

\begin{abstract}
Large language models (LLMs) are deployed on resource-constrained edge devices that adapt to evolving tasks with only limited, delayed supervision from powerful cloud models. Existing cloud-edge LLM systems rely on direct cloud inference or treat adaptation as offline, leaving continuous online adaptation under such constraints unexplored. To enable long-horizon adaptation of edge LLMs, we formulate cloud-edge collaborative reasoning as an online on-policy distillation (OPD) problem, where the edge model learns from cloud supervision and determines distillation triggering and burst duration under exogenous delay, limited budgets, and evolving tasks. We analyze consecutive distillation steps and show that the net benefit is non-monotone, arising from diminishing gains from optimization saturation, delay-induced staleness that scales down each step's effective gain, and continual forgetting. We prove that this yields a minimum-cost finite optimal distillation horizon per burst, characterize it in closed form as a decreasing function of the cloud response delay, and establish a delay-dependent critical per-burst budget below which the horizon scales with the budget and above which it saturates. We develop an online distillation scheduler with hard budget feasibility on every sample path. Experiments on real LLM reasoning tasks validate our theoretical findings and demonstrate improved long-term performance.
\end{abstract}


\section{Introduction}
Large language models (LLMs) are increasingly deployed on resource-constrained edge devices to support latency-sensitive and privacy-aware applications~\cite{yi2025edgemoe,tian2025clone}. However, directly executing large-scale models at the edge remains challenging due to limited computation, memory, and energy resources, while relying solely on remote cloud inference introduces additional communication overhead and service latency~\cite{zhang2024edgeshard}. This motivates cloud--edge collaborative LLM systems, where lightweight edge models handle frequent local requests and powerful cloud models provide additional reasoning capability when required~\cite{liu2026edge,yao2025enhancing}. Such a paradigm enables efficient utilization of cloud intelligence while reducing dependence on expensive remote inference. Nevertheless, long-term deployment introduces a new challenge beyond inference efficiency: the edge model should continuously adapt to evolving user demands and reasoning workloads instead of remaining fixed after deployment~\cite{wang2024comprehensive}. Therefore, enabling effective and sustainable capability evolution for edge LLMs becomes a critical problem.

To improve the capability of lightweight edge models, existing cloud--edge LLM systems mainly follow two complementary directions. The first relies on inference-time collaboration, where challenging requests are selectively routed to cloud models or processed through cascaded architectures to balance accuracy, latency, and communication costs~\cite{chen2024frugalgpt,ye2025jupiter}. The second transfers knowledge from stronger models to lightweight edge models through offline distillation or compression before deployment~\cite{gu2024minillm,liu2024mobilellm}. Although these approaches have significantly advanced cloud--edge inference, they primarily treat the edge model as a fixed component after deployment: cloud models are repeatedly used as external inference engines, or capability transfer is completed before serving begins. Consequently, they provide limited support for continuously improving edge models as workloads evolve. On-policy distillation (OPD) offers a promising direction by allowing the student model to receive supervision on the states it visits, thereby reducing the mismatch between training and deployment behaviors~\cite{ye2025black,zhao2026self}. Unlike offline distillation, OPD enables capability transfer along the student's own deployment trajectory, making it a natural choice for adapting edge LLMs after deployment. However, existing OPD methods primarily study how to optimize the student given teacher supervision, while assuming that the supervision process itself is readily available. In a continuously operating cloud--edge system, supervision acquisition becomes an integral part of adaptation, as cloud guidance must be selectively obtained over time rather than passively consumed. This raises a fundamental question: \emph{how can an edge LLM effectively leverage cloud supervision for continuous adaptation after deployment?}

Despite the potential of OPD, applying it to cloud-edge environments introduces challenges that are absent in conventional distillation settings. In offline training, teacher supervision is typically generated and applied within the same optimization process, allowing the student to learn from timely and consistent guidance~\cite{hinton2015distilling}. In contrast, cloud-based supervision in edge deployment must traverse communication and computation pipelines before reaching the student model. Du4ring this delay, the student parameters and the underlying workload distribution may evolve, making the returned supervision less aligned with the current adaptation state~\cite{kang2026asyncopd,liang2026adwin}. Moreover, continuous adaptation requires balancing improvements on emerging tasks with the preservation of previously acquired capabilities, while cloud supervision incurs non-negligible resource costs and cannot be invoked indefinitely~\cite{kirkpatrick2017overcoming,wang2024comprehensive,ye2025jupiter}. These factors fundamentally change the nature of OPD from a training procedure into a long-horizon adaptation decision problem, where the value of additional supervision depends on the evolving interaction among model state, workload dynamics, and resources. This further raises a fundamental question: \emph{how can an edge LLM dynamically decide when to request cloud supervision and how much adaptation effort to allocate for sustained improvement over long-horizon operation?}

\begin{figure*}[t]
\centering
\includegraphics[width=1.0\textwidth]{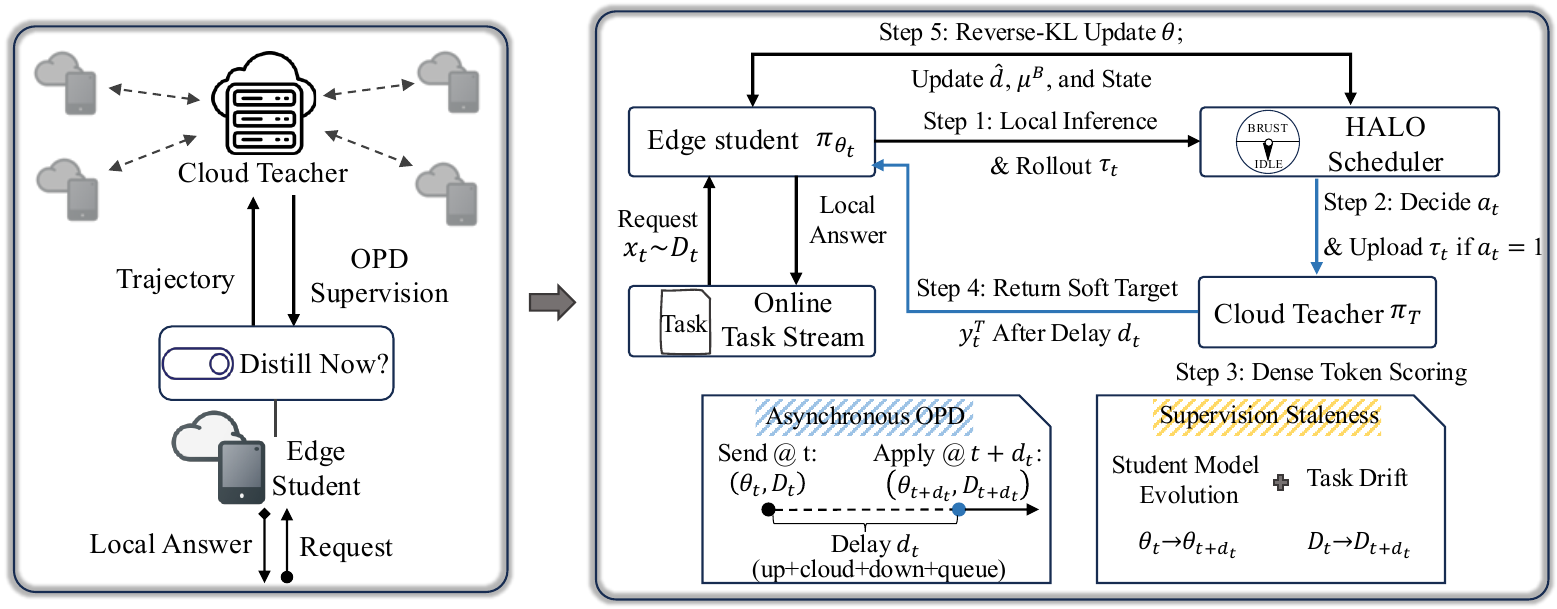}
\caption{Overview of the \textsc{HALO} framework. The edge student serves all requests locally, while the cloud teacher is selectively invoked as a remote supervisor returning delayed token-level OPD targets. The scheduler decides burst triggering and duration from observable signals under delay and a finite budget.}
\label{framework}
\end{figure*}

To address this question, we formulate cloud--edge collaborative reasoning as an \emph{online on-policy distillation scheduling} problem and propose \textsc{HALO} (\textbf{H}orizon-\textbf{A}ware \textbf{L}earning-guided \textbf{O}PD scheduling), as illustrated in Fig.~\ref{framework}. We first analyze consecutive distillation steps within a supervision burst and show that the net benefit is non-monotone, driven by optimization saturation, delay-induced staleness, and continual forgetting. Building on this analysis, we characterize a minimum-cost finite optimal distillation horizon per burst in closed form as a decreasing function of the cloud response delay, and establish a delay-dependent critical per-burst budget below which the horizon scales with the budget and above which it saturates. Finally, we develop an online scheduler that realizes this horizon principle through causal marginal-utility estimation and a virtual budget queue, deciding burst triggering and duration from observable signals alone, with an explicit affordability check that guarantees hard budget feasibility. Our key contributions are summarized as follows:
\begin{itemize}
    \item We formulate a new cloud--edge collaborative reasoning problem for continual edge-LLM adaptation as an online on-policy distillation scheduling problem. Unlike conventional cloud offloading or offline capability transfer, the proposed formulation models the cloud as a delayed supervisor and jointly considers OPD triggering and burst duration under exogenous delay, finite supervision budgets, and evolving workloads.

    \item We theoretically characterize the dynamics of delayed OPD over consecutive supervision steps. By modeling the impact of delay-induced supervision staleness on effective learning gains, we show that the cumulative net benefit of extending an OPD burst can be non-monotone and derive a minimum-cost finite optimal distillation horizon. We further obtain its closed-form dependence on cloud response delay and establish a delay-dependent critical budget that determines whether the effective horizon is budget-limited or utility-limited.

    \item We develop \textsc{HALO}, an online scheduler combining causal utility estimation, burst activation control, and dynamic budget pricing, and establish hard budget feasibility on every sample path.
    Experiments on real-world LLM reasoning tasks evaluate the proposed scheduler.
\end{itemize}

\section{Related Work}

\subsection{Cloud--Edge Collaborative LLM Inference}
Deploying LLMs on resource-constrained edge devices motivates cloud-edge collaborative systems that combine a powerful cloud model with a lightweight edge model~\cite{yi2025edgemoe,liu2026privtune,borzunov2023petals}. A common paradigm offloads difficult requests to the cloud for centralized execution, while the edge serves easy requests locally, using query routing or cascaded inference to trade off accuracy against latency and communication cost~\cite{chen2024frugalgpt,tang2025joint,feng2025distributed}. Another line equips the edge model with stronger capability ahead of deployment through knowledge transfer from the cloud teacher, typically via offline distillation or one-time compression before the model is shipped to the device~\cite{gu2024minillm,liu2026structure,dettmers2022gpt3}. Recent work further explores speculative decoding and collaborative generation between cloud and edge models to accelerate inference while preserving quality~\cite{cai2024medusa,ye2025jupiter,miao2024specinfer}. These works demonstrate that coordinating a strong cloud model with a weak edge model can substantially reduce cost while retaining much of the cloud-level reasoning quality.

Despite these advances, existing cloud--edge LLM systems mainly focus on serving-time cloud offloading or pre-deployment capability transfer, providing limited support for adapting deployed edge models to evolving reasoning workloads. The problem of enabling sustained edge-side adaptation in dynamic environments remains insufficiently characterized, particularly in terms of how cloud resources should be utilized to support long-horizon model evolution.

\subsection{On-Policy Distillation and Online Scheduling}
A parallel line of work studies knowledge transfer and resource allocation under sequential decision-making constraints \cite{zhou2024continual,zheng2025towards}. Knowledge distillation transfers a teacher's behavior to a student through soft targets, and on-policy distillation improves upon offline imitation by supervising the student on the states it actually visits, mitigating the distribution mismatch that arises when a student is trained only on teacher-generated data~\cite{hinton2015distilling,ye2025black,chen2026soda,yuan2026learning}. To decide when to invoke costly supervision under long-term resource limits, budget-constrained online control methods, most notably Lyapunov drift and virtual-queue techniques, convert a global budget into a dynamic per-slot price and admit provable regret or stability guarantees against the best fixed policy~\cite{neely2010stochastic,li2019lyapunov,li2026lyapunov}. Related online learning and bandit formulations further study acquiring informative but expensive feedback under budgets and delayed observations~\cite{settles2009active, pmlr-v291-ryabchenko25a,zierahn2025unified}, showing that on-policy supervision and budget-aware online scheduling are effective when explicit optimal supervision is scarce or costly to obtain.

However, existing distillation methods generally assume synchronous and fresh supervision, while budget-aware online schedulers overlook the impact of delayed supervision on adaptation dynamics. Thus, existing approaches provide limited support for coordinating costly supervision with evolving model states and workloads, leaving open how to effectively manage cloud-assisted adaptation over extended operation.

\section{System Model}

\subsection{Cloud--Edge Architecture and Online Task Stream}

We consider a cloud--edge reasoning system consisting of a powerful cloud teacher and a resource-constrained edge student. Unlike conventional cloud offloading paradigms, where requests are transmitted to the cloud for centralized execution, the edge student in our setting remains responsible for serving all incoming reasoning requests locally. The cloud teacher is selectively invoked as an auxiliary supervisor to provide token-level guidance through on-policy distillation (OPD).

The cloud teacher follows policy $\pi_{\mathrm T}$, while the edge student follows an evolving policy $\pi_{\theta_t}$, where $\theta_t\in\mathbb{R}^{p}$ denotes the student parameters at the beginning of slot $t$. The teacher provides stronger reasoning capability at the cost of additional remote computation and communication overhead, whereas the student operates close to end users with limited resources. We focus on a target edge student, while other users sharing the cloud teacher are abstracted as external workload. Over a horizon of $T$ time slots, the student serves an online stream of reasoning requests. At slot $t$, a request $x_t$ arrives from an unknown distribution $\mathcal D_t$ and is processed by the current student policy $\pi_{\theta_t}$, producing a reasoning trajectory
\begin{align}
\tau_t=(s_{t,1},z_{t,1},\ldots,s_{t,L_t},z_{t,L_t})
\sim \pi_{\theta_t}(\cdot\mid x_t),
\end{align}
where $s_{t,h}$ denotes the reasoning state at step $h$, $z_{t,h}$ represents the generated token or action, and $L_t$ is the trajectory length. The trajectory determines the final response and induces an inference error $\operatorname{err}_t(\theta_t)$ \footnote{The concrete form of $\operatorname{err}_t(\theta_t)$ depends on the downstream task, such as answer failure in mathematical reasoning, execution failure in code generation, or unsuccessful task completion in tool-use scenarios}. The request distribution $\mathcal D_t$ evolves over time to capture changing workloads. We characterize the temporal variation of the task stream as $\delta_t \!\triangleq\! \operatorname{dist}(\mathcal D_{t+1},\mathcal D_t)$, where $\operatorname{dist}(\cdot,\cdot)$ denotes a probability metric (e.g., total variation or Wasserstein distance).

\subsection{Asynchronous On-Policy Distillation Interaction}
The interaction between the edge student and the cloud teacher is governed by an asynchronous supervision mechanism. After serving the incoming request $x_t$ locally and generating the corresponding trajectory $\tau_t$, the edge scheduler determines whether additional supervision from the cloud teacher is required. We denote this binary decision by $a_t\in\{0,1\}$, where $a_t=1$ indicates that the generated trajectory is uploaded for remote OPD supervision, while $a_t=0$ indicates that the student continues local execution without cloud interaction.

With $a_t=1$, the trajectory $\tau_t$ is transmitted to the cloud teacher, which evaluates the student-generated reasoning process and provides token-level soft targets $y^{\mathrm T}_{t,h}\triangleq \pi_{\mathrm T}(\cdot\mid s_{t,h})$, $h\in[L_t]$. Although these targets are produced by the stronger teacher model, the supervision remains on-policy with respect to the edge student, since the supervised states are collected from trajectories generated by the deployed student policy $\pi_{\theta_t}$ rather than from independently sampled teacher rollouts, allowing the returned supervision to directly reflect the states encountered by the deployed model during online operation.

However, unlike conventional synchronous distillation, the requested supervision cannot be immediately applied to the student due to remote communication and computation overhead. Let $d_t\in\{1,\ldots,d_{\max}\}$ denote the response delay of an OPD request initiated at slot $t$. We decompose the delay into
\begin{align}
d_t = d_t^{\mathrm{up}} + d_t^{\mathrm{cloud}} + d_t^{\mathrm{down}} + q_t,
\label{eq:delay-decomposition}
\end{align}
where $d_t^{\mathrm{up}}$, $d_t^{\mathrm{cloud}}$, $d_t^{\mathrm{down}}$, and $q_t$ represent the uplink transmission delay, cloud teacher inference time, downlink transmission delay, and cloud-side queueing delay, respectively. Due to this asynchronous execution, the supervision generated from an earlier trajectory may only become available after the student model and the request distribution have evolved. Let $\mathcal R_t\triangleq\{j<t:a_j=1,\ j+d_j=t\}$ denote the set of OPD requests whose supervision results are returned at slot $t$. For a returned supervision signal initiated at slot $j$, the teacher target is generated from the historical trajectory $\tau_j$ but is applied to the current student parameters $\theta_t$. The corresponding delayed distillation gradient is therefore given by
\begin{align}
g_{j\rightarrow t}^{\mathrm{stale}}(\theta_t) \triangleq \nabla_{\theta} \sum\nolimits_{h=1}^{L_j} D_{\mathrm{KL}} (\pi_{\theta}(\cdot\mid s_{j,h}) \| y^{\mathrm T}_{j,h}) \big|_{\theta=\theta_t}.
\label{eq:stale-target-gradient}
\end{align}

The asynchronous interaction follows a causal execution order within each slot: a request first arrives and is served by the current student; the scheduler then determines whether to initiate a new OPD request based on currently available information; finally, all supervision signals returned from previous OPD requests in $\mathcal R_t$ are applied to update the student model. This ordering captures the online decision constraint that newly requested supervision cannot influence the request that triggered the scheduling decision, while returned supervision only affects future student evolution.

\subsection{Supervision Staleness and Student Dynamics}

The delayed supervision returned from the cloud teacher is generated according to the student trajectory and workload distribution at the time of invocation, but is only applied after the student model and the request stream have evolved over $d_t$ slots. This delay creates a temporal mismatch between the state distribution under which the supervision signal is generated and the state distribution under which it is utilized. To characterize this mismatch, we introduce the state-occupancy distribution $\mu_{\theta,\mathcal D}$ induced by policy $\pi_\theta$ under request distribution $\mathcal D$. Specifically, the staleness of the supervision requested at slot $t$ is defined as $s_t \triangleq \operatorname{dist} (\mu_{\theta_t,\mathcal D_t}, \mu_{\theta_{t+d_t},\mathcal D_{t+d_t}})$. The first distribution characterizes the state-visitation regime from which the teacher target is generated, whereas the second describes the regime in which the target is eventually applied to the evolved student model. Therefore, $s_t$ measures the mismatch introduced by asynchronous supervision rather than the intrinsic quality of the teacher prediction.

The temporal mismatch is jointly induced by the evolution of the student model and the drift of the reasoning workload. Under the Lipschitz continuity of the occupancy distribution with respect to both model parameters and request distributions, the staleness can be bounded as
\begin{align}
s_t \leq L_{\mu} \left\| \theta_{t+d_t}-\theta_t \right\| + L_{\mathcal D} \operatorname{dist} (\mathcal D_t,\mathcal D_{t+d_t}),
\label{eq:staleness-decomposition}
\end{align}
where the first term captures the state mismatch caused by local student adaptation, while the second term reflects the change in the encountered workload during the supervision delay. This decomposition reveals the fundamental coupling in the cloud--edge reasoning system: the value of remote supervision is determined not only by the response delay itself, but also by how rapidly the local model and operating environment evolve during the delay.

To quantify the remaining utility of delayed supervision, we associate each returned target with an effective-supervision coefficient $\rho_t=R(s_t)$, where $R:[0,s_{\max}] \rightarrow [\rho_{\min},\rho_0]$, $0<\rho_{\min}\leq\rho_0$, $R(0)=\rho_0$, and $R(\cdot)$ is non-increasing. The coefficient $\rho_t$ characterizes the extent to which a historical teacher target remains informative for the current student state, rather than indicating whether the original teacher prediction is correct. In particular, a target may be optimal for the trajectory from which it was generated but provide limited optimization benefit after the student policy and workload distribution have shifted. The returned teacher targets are applied through OPD without replay mechanisms or additional continual-learning regularization in the student training objective. For a target generated from trajectory $\tau_j$ and returned at slot $t=j+d_j$, the student minimizes the per-token KL divergence $\sum\nolimits_{h=1}^{L_j} D_{\mathrm{KL}} (\pi_\theta(\cdot|s_{j,h}) \| y^{\mathrm T}_{j,h})$ between its policy and the teacher targets over the collected states.

During optimization, the historical trajectory and teacher targets are treated as fixed supervision samples, and gradients are computed only regarding the current student parameters. Although the supervision target becomes stale when applied, the corresponding trajectory remains on-policy with respect to the deployed student policy at the collection time. Using the returned supervision set $\mathcal R_t$, the student evolution follows
\begin{align}
\theta_{t+1} = \theta_t - \eta \sum\nolimits_{j\in\mathcal R_t} (g_{j\rightarrow t}^{\mathrm{stale}}(\theta_t)+\xi_{j,t}),
\label{eq:student-dynamics}
\end{align}
where the learning rate $\eta>0$ and $\xi_{j,t}$ denotes stochastic-gradient noise. The effective-supervision coefficient $\rho_j$ does not alter the implemented gradient update and measures how much useful learning signal remains after delayed application. 

\subsection{Resource Constraints and Causal Information Structure}
The student dynamics characterize how delayed teacher supervision influences the evolution of the edge model. To determine whether such supervision should be requested, the scheduler must additionally consider the resource expenditure associated with each OPD invocation and the information available at the decision time. We associate each remote OPD request with a bounded and time-varying invocation cost $c_t^{\mathrm{dist}} \in [c_{\min},c_{\max}]$, $0<c_{\min}\leq c_{\max}<\infty$, which captures the communication overhead for uploading student trajectories, the computation cost incurred by cloud-teacher inference, and the transmission cost of returning token-level supervision signals. We assume that $c_t^{\mathrm{dist}}$ is observable before selecting the scheduling action $a_t$, whereas the response delay $d_t$ remains unknown until the requested supervision is completed. The cumulative expenditure over the horizon is constrained by $\sum\nolimits_{t=1}^{T} a_t c_t^{\mathrm{dist}} \leq B$, where $B$ denotes the total OPD budget over the finite horizon of $T$ slots. For continuing services, the constraint can be equivalently characterized via the average budget rate $b\triangleq B/T$, where the two quantities describe different operational scales: $B$ limits the overall resource consumption throughout the horizon, whereas $b$ determines the sustainable long-term supervision rate.

Given the causal nature of online scheduling, the decision at slot $t$ can only depend on information before initiating a new request. The scheduler observes the current trajectory, the associated invocation cost, the current student parameters, and the supervision results returned from previously completed OPD requests. In contrast, the response delay of the newly initiated request is not available at the decision time. We characterize the causal information through the history
\begin{align}
\! \mathcal H_t \triangleq \sigma (x_{1:t}, \tau_t, c_{1:t}^{\mathrm{dist}}, a_{1:t-1}, \{(d_j,y_j^{\mathrm T}):j \!+\! d_j \!<\! t\}, \theta_t).
\label{eq:online-history}
\end{align}
where the returned delays and teacher targets include only OPD requests completed before the slot-$t$ decision. The remaining budget is measurable with respect to $\mathcal H_t$, since it is determined by historical scheduling actions and their associated costs. To estimate the current remote-service condition without accessing future latency information, the scheduler maintains a causal delay estimator $\hat d_t$ based on previously completed OPD requests. Let $\bar d_t \triangleq \frac{1}{|\mathcal R_t|}\sum\nolimits_{j\in\mathcal R_t} d_j$ denote the average delay of supervision requests completed at slot $t$ whenever $\mathcal R_t\neq\varnothing$. An exponentially weighted update is given by
\begin{align}
\hat d_{t+1} =
\begin{cases}
(1-\beta_d)\hat d_t+\beta_d\bar d_t,
& \mathcal R_t\neq\varnothing, \\ 
\hat d_t,
& \mathcal R_t=\varnothing,
\end{cases}
\ 
\beta_d\in(0,1].
\label{eq:delay-estimator}
\end{align}

An admissible scheduling policy therefore selects $a_t$ as an $\mathcal H_t$-measurable decision and cannot condition on the unrealized delay $d_t$. The delay estimate $\hat d_t$ is itself an $\mathcal H_t$-measurable statistic derived only from completed supervision requests. 

\subsection{Problem Formulation} 
We introduce an intertemporal trade-off in remote supervision: an OPD invocation consumes supervision budget immediately, while its benefit is realized only after the returned supervision updates the student model. We define the per-slot system loss as
\begin{align}
\ell_t \triangleq \operatorname{err}_t(\theta_t) + \lambda_F F_t(\theta_t),
\label{eq:per-slot-loss}
\end{align}
where the two terms represent current inference error and capability degradation over previous workloads, respectively.
The coefficient $\lambda_F\geq0$ controls the importance of capability retention.
The retention metric $F_t$ guides scheduling, while the hard budget constrains supervision expenditure.

An OPD invocation affects future student parameters through \eqref{eq:student-dynamics}, so the scheduler allocates limited supervision across time to improve inference performance while preserving previous capabilities.
Let $\Pi_{\mathrm c}$ denote the causal policy class, where each policy $\pi=\{\pi_t\}_{t=1}^{T}$ selects $a_t=\pi_t(\mathcal H_t)$. The budget-constrained online OPD scheduling problem is formulated as
\begin{subequations}
\label{prob:online-opd}
\begin{align}
\!\!\! \mathbf{P1}: \min_{\pi\in\Pi_{\mathrm c}}
& \mathbb E_{\pi} \left[\sum\nolimits_{t=1}^{T}(\operatorname{err}_t(\theta_t) \!+\! \lambda_F F_t(\theta_t))\right] \!\!\!\! \label{prob:objective} \\
\mathrm{s.t.} \quad & \sum\nolimits_{t=1}^{T} a_t c_t^{\mathrm{dist}} \leq B, a_t\in\{0,1\}, t\in[T] \label{prob:budget} \\
& \theta_{t+1} = \theta_t -\eta \sum\nolimits_{j\in\mathcal R_t} (g_{j\rightarrow t}^{\mathrm{stale}}(\theta_t)+\xi_{j,t})
\label{prob:dynamics}
\end{align}
\end{subequations}

The expectation is taken over the request stream, response delays, stochastic-gradient noise, and policy randomness. $\mathbf{P1}$ is a stateful online control problem: scheduling actions influence future model evolution, the workload distribution changes over time, and future delays are unavailable at decision time. Therefore, the problem cannot be decomposed into independent per-slot optimizations.

The formulation involves two temporal scales. The rollout horizon $L_t$ characterizes the number of reasoning steps within a trajectory $\tau_t$ and determines the granularity of token-level OPD supervision. At a higher scheduling level, we introduce an OPD burst as a sequence of consecutive OPD invocations triggered during a continuous supervision phase, where $K$ denotes its length, enabling the following analysis.

\section{Delay-Aware Distillation Horizon Analysis} \label{sec:horizon-analysis}

In this section, we study how cloud response delay affects the effective duration of an OPD burst. Directly optimizing $\mathbf{P1}$ is challenging due to delayed supervision feedback and the coupled evolution of student parameters and workloads. Instead, we extract the local structure induced by consecutive OPD invocations and characterize how the marginal utility of extending a burst changes under a stable delay regime. This analysis leads to an intra-burst stopping criterion that captures the impact of supervision delay on OPD scheduling.

\subsection{Analytical Setting}
We consider an OPD burst initiated at an arbitrary slot $t_0$. The index $k\in\{1,2,\ldots\}$ denotes the order of consecutive OPD invocations within the burst and is distinguished from the global slot index. We focus on a local regime where the student model evolves gradually, and the workload distribution changes smoothly, enabling the analysis of burst-level scheduling behavior without requiring an explicit characterization of the global nonconvex and nonstationary learning dynamics.

\begin{assumption}[Bounded local evolution] \label{ass:bounded-evolution}
Within a burst and its response-delay window, the student evolution and workload drift are bounded as $\|\theta_{t+1}-\theta_t\| \leq u_{\max}$ and $0\leq\delta_t\leq\delta_{\max}$. Moreover, the state-occupancy distribution is locally Lipschitz with respect to the student parameters and request distributions:
\begin{align}
\operatorname{dist} (\mu_{\theta,\mathcal D}, \mu_{\theta',\mathcal D'}) \leq L_\mu \|\theta-\theta'\| + L_{\mathcal D} \operatorname{dist} (\mathcal D,\mathcal D').
\label{eq:occupancy-lipschitz}
\end{align}
\end{assumption}

\begin{assumption}[Linear residual convergence~\cite{bottou2018optimization}] \label{ass:local-saturation}
Let $\Phi_k$ denote the remaining improvable OPD residual after $k$ fresh updates, measured relative to the capacity-limited teacher projection. For $\Phi_0>0$, OPD updates in the local regime follow a linear contraction: $\Phi_k=q\Phi_{k-1}$, $q\in(0,1)$.
\end{assumption}

The expected improvement contributed by the $k$-th fresh OPD invocation is the residual reduction it produces, which follows directly from Assumption~\ref{ass:local-saturation}:
\begin{align}
G_k^{\mathrm{fresh}} \triangleq \Phi_{k-1}-\Phi_k = G_0\,q^{k-1}, G_0 \triangleq (1-q)\Phi_0.
\label{eq:fresh-gain-geometric}
\end{align}

Thus the geometric decay $G_{k+1}^{\mathrm{fresh}}=q G_k^{\mathrm{fresh}}$ and its monotone decrease are consequences of local linear convergence rather than a separate modeling choice, with $q$ interpreted as the per-update contraction rate and $G_0$ as the first-step fresh gain.

For an additional OPD invocation within a burst, let $\bar D\geq0$ and $\bar c^{\mathrm{dist}}>0$ denote the expected marginal retention penalty and invocation cost.
With a fixed local budget opportunity price $\mu_{\mathrm{bud}}\geq0$, define
\begin{align}
C_{\mathrm{loc}}\triangleq\lambda_F\bar D+\mu_{\mathrm{bud}}\bar c^{\mathrm{dist}}>0.
\label{eq:local-marginal-cost}
\end{align}
The positivity condition requires at least one of the weighted retention penalty and budget opportunity cost to be positive.
Section~\ref{subsec:budget-aware-policy} uses the dynamic price $Q_t/V$ to account for changing budget scarcity.

\subsection{Delay-Induced Supervision Degradation} \label{subsec:delay-to-supervision}

We first quantify how cloud response delay reduces the utility of remote supervision through supervision staleness. The following lemma establishes a direct relationship between the delay incurred during supervision delivery and the mismatch between the target generation and application stages.

\begin{lemma}[Delay--staleness bound] \label{lem_delay_staleness}
Under Assumption~\ref{ass:bounded-evolution}, the staleness of a target requested at slot $t$ satisfies
$s_t \leq d_t\,v_{\mathrm{loc}}$,
where $v_{\mathrm{loc}} \triangleq v_{\mathrm{upd}} + v_{\mathrm{drift}}$ aggregates the model evolution rate $v_{\mathrm{upd}} \triangleq L_\mu u_{\max}$ and the workload drift rate $v_{\mathrm{drift}} \triangleq L_{\mathcal D}\delta_{\max}$.
\end{lemma}

Lemma~\ref{lem_delay_staleness} shows that delay affects supervision effectiveness through the evolution of the student model and workload during the response interval. A larger adaptation rate or faster workload drift amplifies the mismatch induced by the same response delay. For a locally stable delay regime with characteristic delay $\bar d$, we use $s_{\mathrm{char}}(\bar d) \triangleq \bar d\,v_{\mathrm{loc}}$ as the characteristic staleness scale.
We model the effective gain of the $k$-th OPD invocation as
\begin{align}
G_k(\bar d) \triangleq R (s_{\mathrm{char}}(\bar d)) G_k^{\mathrm{fresh}} = G_0 R (s_{\mathrm{char}}(\bar d)) q^{k-1},
\label{eq:delay-aware-general-gain}
\end{align}
where the effectiveness factor $R (s_{\mathrm{char}}(\bar d))$ captures the degradation caused by delayed supervision, while $q^{k-1}$ represents the intrinsic marginal-gain decay within a burst due to local linear convergence in \eqref{eq:fresh-gain-geometric}. Hence, delay scales the overall gain profile, whereas the invocation index determines the relative decay across consecutive OPD updates. For analytical tractability, we adopt the exponential instantiation $R(s) = \rho_0\exp(-\alpha s)$, $\alpha > 0$. Substituting $s_{\mathrm{char}}(\bar d)$ into \eqref{eq:delay-aware-general-gain} yields
\begin{align}
G_k(\bar d) = G_0\rho_0 \exp (-\alpha\bar d\,v_{\mathrm{loc}}) q^{k-1}.
\label{eq:closed-form-delay-aware-gain}
\end{align}

The subsequent horizon analysis only relies on the monotonicity of $R(\cdot)$. The exponential form is introduced only to derive an explicit relationship between the optimal burst length and the delay regime.

\subsection{Optimal Intra-Burst Horizon} \label{subsec:optimal-horizon}
The marginal utility of the $k$-th OPD invocation within a burst is $\widetilde\phi_k(\bar d)\triangleq G_k(\bar d)-C_{\mathrm{loc}}$, where $G_k(\bar d)$ denotes the delay-dependent effective gain in \eqref{eq:closed-form-delay-aware-gain} and $C_{\mathrm{loc}}$ is the marginal cost in \eqref{eq:local-marginal-cost}. Accordingly, the cumulative utility of a burst with depth $K$ is
\begin{align}
\widetilde{\mathcal G}(K;\bar d)\triangleq\sum\nolimits_{k=1}^{K}\widetilde\phi_k(\bar d), \widetilde{\mathcal G}(0;\bar d)=0 .
\label{eq:cumulative-local-utility}
\end{align}

\begin{theorem}[Optimal Horizon]
\label{thm_local_horizon}
Under Assumption~\ref{ass:local-saturation}, the local gain model in \eqref{eq:delay-aware-general-gain}, and $C_{\mathrm{loc}}>0$, with the exponential effectiveness model \eqref{eq:closed-form-delay-aware-gain}, if $G_1(\bar d)>C_{\mathrm{loc}}$, the marginal utility $\widetilde\phi_k(\bar d)$ decreases strictly with $k$ and transitions once from positive to non-positive. The minimum-cost optimal burst horizon is
\begin{align}
K^*(\bar d)\triangleq
\max\{k\ge1:\widetilde\phi_k(\bar d)>0\}
=\bigl\lceil K_{\mathrm c}^*(\bar d)\bigr\rceil-1,
\label{eq:local-optimal-horizon}
\end{align}
where $K_{\mathrm c}^*(\bar d)>1$ is the continuous root of $\widetilde\phi_k(\bar d)=0$:
\begin{align}
K_{\mathrm c}^*(\bar d)=1+\frac{\log(G_0\rho_0/C_{\mathrm{loc}})
-\alpha\bar d\,v_{\mathrm{loc}}}{-\log q}.
\label{eq:continuous-local-horizon}
\end{align}
The maximizer of $\widetilde{\mathcal G}(K;\bar d)$ is uniquely $K^*(\bar d)$ when $K_{\mathrm c}^*(\bar d)\notin\mathbb{Z}$, and ties with $K^*(\bar d)+1$ when $K_{\mathrm c}^*(\bar d)\in\mathbb{Z}$. If $G_1(\bar d)\le C_{\mathrm{loc}}$, then $\widetilde\phi_1(\bar d)\le 0$, resulting in $K_{\mathrm c}^*(\bar d)\le 1$ and $K^*(\bar d)=0$ (tied with $K=1$ if $G_1(\bar d)=C_{\mathrm{loc}}$).
\end{theorem}

Theorem~\ref{thm_local_horizon} characterizes the useful horizon of an individual OPD burst under a fixed delay regime. In the idealized single-machine setting with instantaneous supervision, the corresponding horizon is obtained by evaluating $K_{\mathrm c}^*(0)$. The reduction caused by cloud--edge delay is
\begin{align}
K_{\mathrm c}^*(0)-K_{\mathrm c}^*(\bar d)=\frac{\alpha\bar d\,v_{\mathrm{loc}}}{-\log q},
\label{eq:delay-induced-reduction}
\end{align}
which isolates the staleness penalty from the optimization-saturation and retention terms that keep $K_{\mathrm c}^*(0)$ finite.

\subsection{Horizon Sensitivity and Budget Constraint}

The closed-form relaxation in \eqref{eq:continuous-local-horizon} characterizes how the useful burst horizon varies with system conditions and scheduling preferences. Since $K^*(\bar d)=\max\{0,\lceil K_{\mathrm c}^*(\bar d)\rceil-1\}$, its sensitivity follows directly from $K_{\mathrm c}^*(\bar d)$. The response delay $\bar d$ introduces a negative linear term, while the retention weight and budget price $\lambda_F,\mu_{\mathrm{bud}}$ increase $C_{\mathrm{loc}}$ and reduce the logarithmic term. Therefore, $K_{\mathrm c}^*$ decreases monotonically with $\bar d$, $\lambda_F$, and $\mu_{\mathrm{bud}}$. In particular, $K_{\mathrm c}^*(0)-K_{\mathrm c}^*(\bar d)=\alpha\bar d\,v_{\mathrm{loc}}/(-\log q)$ quantifies the horizon reduction caused by supervision staleness, which becomes larger under faster student evolution or workload drift. The above horizon assumes that sufficient supervision budget is available for the burst. Under the global budget constraint in \eqref{prob:budget}, let $B_{\mathrm{burst}}$ denote the budget allocated to the current burst. For constant invocation cost $c_k^{\mathrm{dist}}=\bar c^{\mathrm{dist}}$, the budget-feasible burst depth is characterized as follows.

\begin{proposition}[Budget-limited effective horizon] \label{prop_effective_horizon}
Under the conditions of Theorem~\ref{thm_local_horizon} and constant invocation cost, for $B_{\mathrm{burst}}\geq0$, the minimum-cost optimal budget-feasible burst depth is
\begin{align} \label{K_eff}
K_{\mathrm{eff}}^*(\bar d) = \min \left\{K^*(\bar d), \left\lfloor\frac{B_{\mathrm{burst}}}{\bar c^{\mathrm{dist}}}\right\rfloor\right\}.
\end{align}
\end{proposition}

Define the critical burst budget $B_c(\bar d)\triangleq K^*(\bar d)\,\bar c^{\mathrm{dist}}$ and the continuous budget-feasible envelope $\widetilde K_{\mathrm{eff}}^*(\bar d)\triangleq\min\{K^*(\bar d),\,B_{\mathrm{burst}}/\bar c^{\mathrm{dist}}\}$. From Proposition~\ref{prop_effective_horizon},
\begin{align}
\frac{\partial \widetilde K_{\mathrm{eff}}^*(\bar d)}{\partial B_{\mathrm{burst}}} =
\begin{cases}
\dfrac{1}{\bar c^{\mathrm{dist}}}, & B_{\mathrm{burst}}<B_c(\bar d), \\
0, & B_{\mathrm{burst}}>B_c(\bar d),
\end{cases}
\end{align}
which indicates that the burst is budget-limited below $B_c(\bar d)$ and utility-limited above it. Moreover, because $B_c(\bar d)=K^*(\bar d)\,\bar c^{\mathrm{dist}}$ and $\partial K_{\mathrm c}^*(\bar d)/\partial\bar d<0$, the critical budget is nonincreasing with delay. Hence, larger response delay reduces both the useful burst horizon and the budget required to reach the corresponding utility limit.

\section{Online Distillation Scheduling} \label{sec:online-control}

\subsection{Observable Marginal-Utility Estimation} \label{subsec:observable-utility}

The horizon analysis in Section~\ref{sec:horizon-analysis} characterizes the marginal utility within an OPD burst. However, the required quantities are not directly available at scheduling time. We therefore construct causal estimators for the effective supervision gain, fresh OPD benefit, and retention degradation.

From \eqref{eq:online-history}, the delay of a newly initiated OPD request is unknown before completion. We estimate the current delay regime with $\widehat d_t$ from \eqref{eq:delay-estimator}. Based on Lemma~\ref{lem_delay_staleness}, the corresponding staleness and supervision effectiveness are estimated as $\widehat s_t=\widehat d_t\,\widehat v_{\mathrm{loc},t}$, $\widehat\rho_t=R(\widehat s_t)$, where $\widehat v_{\mathrm{loc},t}$ is the estimated local evolution rate. The fresh OPD benefit is predicted by a causal model $F_{\psi_t}$ learned from completed OPD interactions. Given trajectory features $h_t$, we estimate $\widehat A_t=F_{\psi_t}(h_t)$. After the supervision result is returned, the observed improvement is used to update $F_{\psi_t}$. Combining the fresh gain estimate and delay-induced effectiveness yields $\widehat\Delta_t^+=\widehat\rho_t\widehat A_t$, consistent with the decomposition in \eqref{eq:delay-aware-general-gain}. Similarly, the marginal retention degradation is estimated as $\widehat\Delta_t^-=H_{\omega_t}(h_t,\theta_t)$, where $H_{\omega_t}$ is updated using the observed change of the retention functional over previous workloads. The online controller estimates the learning benefit net of retention degradation as
\begin{align} \label{eq:estimated-immediate-utility}
\widehat u_t \triangleq \widehat\Delta_t^+ - \lambda_F\widehat\Delta_t^-,
\end{align}
which combines predicted learning gain and retention cost.
The virtual queue supplies the dynamic budget price used in the scheduling decision.

\subsection{Hysteretic Burst Control} \label{subsec:hysteretic-control}
The utility estimator determines whether an ongoing burst should continue, but it does not determine when supervision should be activated. We therefore introduce a hysteretic controller to regulate burst initiation under time-varying service conditions. Let $\widehat g_t$ denote an observable estimate of the current service quality gap, which can be obtained from uncertainty estimates, verifier feedback, prediction errors, or teacher--student performance discrepancy. We introduce two thresholds $0\leq \underline g < \overline g$ and maintain a controller state $Z_t\in\{\textsc{Idle},\textsc{Burst}\}$. When the controller is idle, a new burst is triggered only when the quality gap crosses the upper threshold. This hysteresis prevents repeated activations after burst termination when the gap remains within the activation region. The provisional state before scheduling the current slot is defined as
\begin{align} \label{eq:hysteresis-transition}
\widetilde Z_t =
\begin{cases}
\textsc{Burst}, & Z_t=\textsc{Idle}, \; \widehat g_{t-1}<\overline g \leq \widehat g_t, \\
\textsc{Idle}, & Z_t=\textsc{Burst}, \; \widehat g_t\leq\underline g, \\
Z_t, & \text{otherwise}. 
\end{cases}
\end{align}

The hysteretic controller regulates burst activation and termination, while the budget-adjusted utility determines the burst depth by issuing additional OPD requests only when the estimated utility is positive and sufficient budget remains. These two mechanisms correspond to the two-level decision structure of the original problem: burst activation under evolving service conditions and intra-burst allocation within a local supervision episode. After termination, the controller returns to the idle state and can initiate a new burst when the quality gap crosses the activation threshold again and budget is available.

\begin{algorithm}[t]
\caption{\textsc{HALO}: Horizon-Aware OPD Scheduling}
\label{alg:HALO}

\begin{algorithmic}[1]

\REQUIRE
Student parameters $\theta_1$;
budget $B$;
thresholds $\underline g,\overline g$;
queue weight $V$;
delay smoothing factor $\beta_d$

\STATE Initialize
$Z_1\gets\textsc{Idle}$,
$Q_1\gets0$,
$B_1^{\mathrm{r}}\gets B$

\STATE Initialize causal estimators
$\widehat d_1,F_{\psi_1},H_{\omega_1},\widehat v_{\mathrm{loc},1}$

\FOR{$t=1,\ldots,T$}

\STATE Observe request $x_t$ and generate
$\tau_t\sim\pi_{\theta_t}(\cdot|x_t)$

\STATE Serve locally and obtain quality-gap estimate $\widehat g_t$

\STATE Update provisional burst state $\widetilde Z_t$
according to \eqref{eq:hysteresis-transition}

\STATE Estimate immediate utility $\widehat u_t$
according to \eqref{eq:estimated-immediate-utility}

\STATE Compute
$M_t\gets V\widehat u_t-Q_t c_t^{\mathrm{dist}}$

\STATE Select action $a_t$
according to \eqref{eq:halo-action}

\IF{$a_t=1$}
    \STATE Upload $\tau_t$ and request teacher supervision
\ENDIF

\STATE Apply returned OPD supervision from $\mathcal R_t$

\STATE Update estimators with OPD feedback

\STATE Update virtual budget queue and remaining budget

\STATE Update controller state using \eqref{eq:controller-state-update}

\ENDFOR

\end{algorithmic}
\end{algorithm}

\begin{figure*}[t]
\centering
\subfloat[Finite optimal burst horizon]{
    \includegraphics[width=0.30\textwidth]{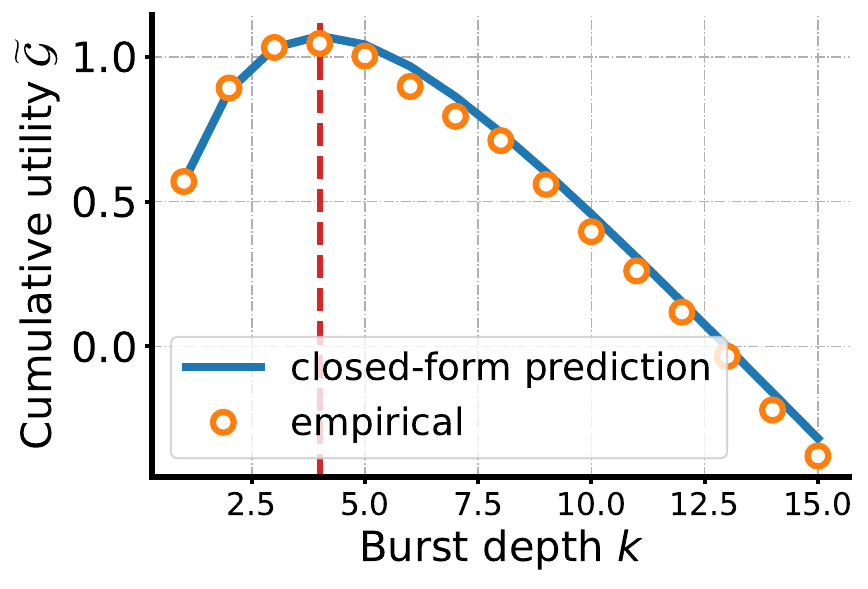}}
\subfloat[Delay monotonicity of $K^{*}$]{
    \includegraphics[width=0.30\textwidth]{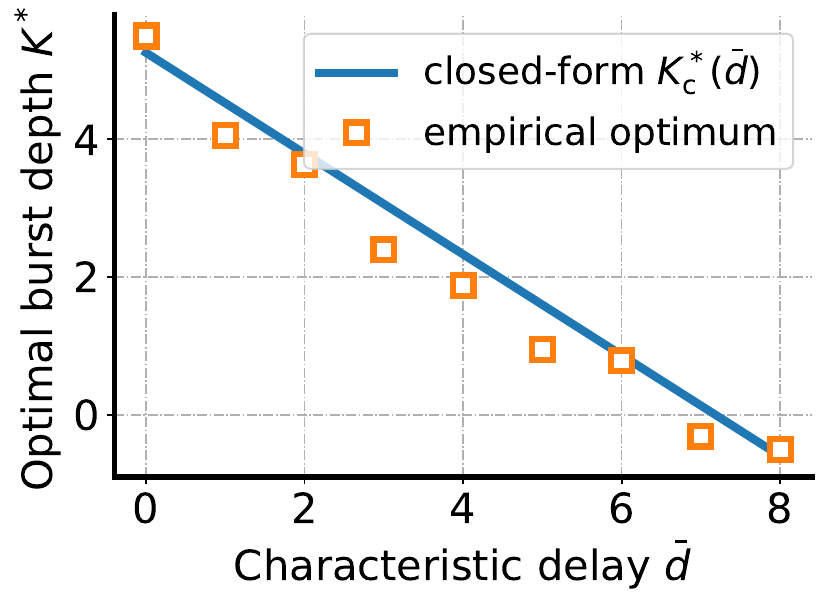}}
\subfloat[Budget-limited effective horizon]{
    \includegraphics[width=0.30\textwidth]{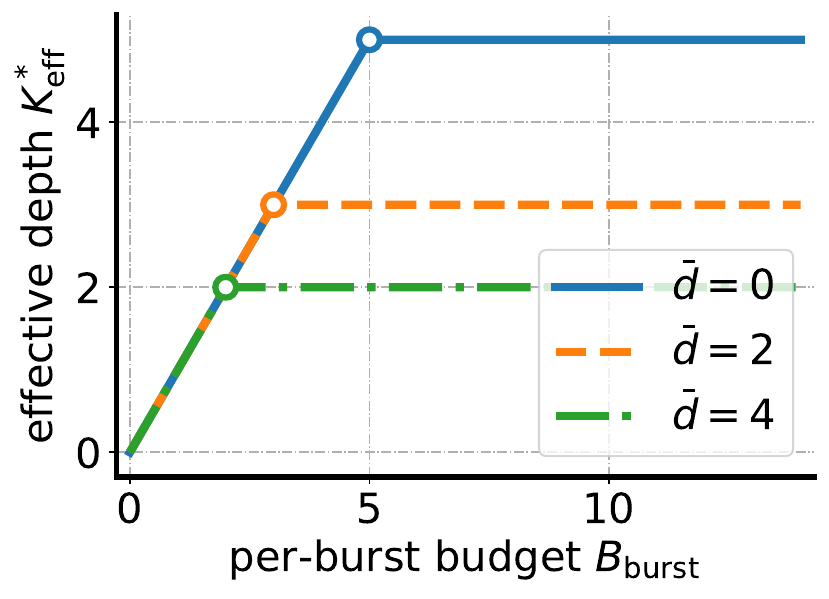}}
\caption{Burst-horizon behavior under varying delay and budget: (a) a finite optimal horizon $K^*$ from the unimodal utility; (b) $K^*$ shrinking with delay $\bar d$; (c) budget- vs.\ utility-limited effective horizon $K_{\mathrm{eff}}^*$.}
\label{theory_validation}
\end{figure*}

\subsection{Budget-Aware Online Policy} \label{subsec:budget-aware-policy}

The previous subsections provide causal estimates of OPD utility and regulate burst activation. We then integrate these components with the global budget constraint to construct the complete online scheduler and \textsc{HALO} (\textbf{H}orizon-\textbf{A}ware \textbf{L}earning-guided \textbf{O}PD scheduling), an online policy that implements the delay-dependent burst-horizon principle through causal utility estimation under a finite supervision budget.

The global budget couples decisions across different bursts. To capture the opportunity cost of current supervision usage, we maintain a virtual budget queue $Q_{t+1} = [Q_t + a_t c_t^{\mathrm{dist}} - b]_+$, $b=B/T$, where $Q_1=0$. A larger $Q_t$ indicates that previous OPD consumption exceeds the desired average budget rate. The ratio $Q_t/V$ is the online counterpart of the local opportunity price $\mu_{\mathrm{bud}}$ in Section~\ref{sec:horizon-analysis}. Given the estimated immediate utility $\widehat u_t$, we define $M_t \triangleq V\widehat u_t - Q_t c_t^{\mathrm{dist}}$, where $V$ balances immediate OPD benefit and long-term budget preservation. The remaining hard budget is additionally tracked as $B_t^{\mathrm{r}} \triangleq B- \sum\nolimits_{j=1}^{t-1} a_jc_j^{\mathrm{dist}}$. The OPD scheduling action is then
\begin{align} \label{eq:halo-action}
a_t = \mathbb I \left\{\widetilde Z_t=\textsc{Burst}, M_t>0, c_t^{\mathrm{dist}} \leq B_t^{\mathrm{r}} \right\}.
\end{align}

An OPD request is issued when the system is in burst mode, the estimated utility exceeds the budget opportunity cost, and sufficient budget remains. The controller state is then updated
\begin{align}
\! Z_{t+1} \!=\! \begin{cases}
\textsc{Idle}, & \!\!\!\! \widetilde Z_t=\textsc{Burst}, (M_t \leq \, 0 \, \text{or}\, c_t^{\mathrm{dist}}>B_t^{\mathrm{r}}), \\
\widetilde Z_t, & \text{otherwise}.
\end{cases}
\label{eq:controller-state-update}
\end{align}

Thus, the hysteresis controller determines burst activation, while the budget-adjusted score governs burst continuation. The complete procedure is summarized in Alg.~\ref{alg:HALO}. Rather than explicitly computing the analytical horizon $K^*(\bar d)$, \textsc{HALO} realizes the same principle through the causal estimators above: a larger response delay lowers $\widehat\rho_t$, a stronger retention degradation enlarges $\widehat\Delta_t^-$, and the virtual budget queue adapts supervision intensity under the global budget constraint.

The affordability check in \eqref{eq:halo-action} ensures $B_{t+1}^{\mathrm r}=B_t^{\mathrm r}-a_tc_t^{\mathrm{dist}}\geq0$ whenever $B_t^{\mathrm r}\geq0$.
Starting from $B_1^{\mathrm r}=B$, induction gives $\sum\nolimits_{t=1}^{T}a_tc_t^{\mathrm{dist}}\leq B$ on every sample path.

After a burst terminates, the controller remains idle until a new upward crossing of the activation threshold occurs.
A persistently high quality gap alone therefore does not repeatedly restart supervision.
A new crossing triggers an OPD request when the budget-adjusted score is positive and sufficient budget remains.

\section{Experiments}
\subsection{Experiment Settings}
We instantiate the cloud--edge system with an edge student \texttt{Qwen2.5-1.5B} on a single RTX~4090 and a cloud teacher \texttt{Qwen3.5-Plus} API. The request stream alternates between two task types, mathematical reasoning (GSM8K) and factual question answering (MMLU), so that the request distribution $\mathcal D_t$ drifts as the active task switches; the switching frequency controls the drift level, from block-wise alternation (low $V_T$) to rapid interleaving (high $V_T$). The student serves each request locally and is updated online by LoRA ($r{=}16$, $\alpha{=}32$ on the $\{q,k,v,o\}$-projections, base frozen). When $a_t{=}1$, the \emph{student-generated} trajectory $\tau_t$ is uploaded and scored by the teacher, keeping the supervision on-policy. We use the top-$5$ truncated (renormalized) teacher distribution as the soft target and optimize $D_{\mathrm{KL}}(\pi_\theta\|y^{\mathrm T})$ over this support, with tokens aligned across the shared Qwen tokenizer. Each returned target is applied after a software-injected delay $d_t$ via a timestamped buffer, so that the characteristic delay $\bar d$ can be swept while other factors are fixed, and the student performs one LoRA gradient step per returned target. The invocation cost $c_t^{\mathrm{dist}}$ is measured by the token usage of each OPD call, known at decision time while the delay $d_t$ is not.

\begin{table}[t]
\centering
\setlength{\tabcolsep}{5pt}
\resizebox{0.48\textwidth}{!}{
\begin{tabular}{ccccccc}
\toprule
& \multicolumn{4}{c}{Accuracy (\%) by ($\bar d$, $V_T$)} & & \\
\cmidrule(lr){2-5}
\multirow{-2.6}{*}{\makecell{\centering\textbf{Methods}}} & (L, L) & (L, H) & (H, L) & (H, H) & \multirow{-2.6}{*}{\makecell{\centering Ret.(\%)}} & \multirow{-2.6}{*}{\makecell{\centering Bud.(\%)}}  \\
\midrule
\textsc{Never}          & 61.7 & 54.3 & 61.7 & 54.3 & 100.0 & \phantom{0}0.0 \\
\textsc{Always}         & 66.8 & 63.6 & 60.4 & 56.9 & 78.6 & 100.0 \\
\textsc{Fixed-rate}     & 67.2 & 63.1 & 62.7 & 58.2 & 86.4 & 100.0 \\
\textsc{Random}         & 66.3 & 61.8 & 61.6 & 56.7 & 84.7 & 100.0 \\
\textsc{Delay-agnostic} & 67.9 & 65.2 & 61.1 & 57.6 & 85.8 & 100.0 \\
\textsc{HALO} (ours)    & \textbf{68.4} & \textbf{66.7} & \textbf{65.3} & \textbf{63.2} & \textbf{92.7} & \phantom{0}86.5 \\
\bottomrule
\end{tabular}}
\caption{Task performance across the delay-drift regimes ($\mathrm{L/H}=$ low/high). Acc.: success rate under (low/high) $\bar d$ and $V_T$; Ret.: score retained on the alternate task; Bud.: consumed fraction of budget $B$. Best per column in \textbf{bold}.}
\label{tab:e2e}
\end{table}

\subsection{Experimental Results}
We validate the theoretical predictions of the delay-aware burst-horizon analysis in Fig.~\ref{theory_validation}. The results consistently match the derived structural properties. Fig.~\ref{theory_validation}(a) shows that the cumulative utility exhibits a unimodal pattern with a unique optimum, where the empirical peak closely matches the predicted horizon $K^*(\bar d)$, confirming that optimization saturation and retention cost naturally induce a finite supervision horizon. Fig.~\ref{theory_validation}(b) further verifies the delay dependence: the optimal burst depth decreases monotonically with the characteristic delay $\bar d$ and follows the closed-form prediction, demonstrating that cloud latency reduces effective supervision through staleness. Fig.~\ref{theory_validation}(c) confirms the budget transition predicted by Proposition~\ref{prop_effective_horizon}: the continuous budget-feasible envelope grows linearly under budget-limited regimes and saturates once supervision becomes utility-limited, with larger delays reducing both the attainable horizon and the critical budget. 

TABLE~\ref{tab:e2e} reports the end-to-end performance under different delay--drift regimes. \textsc{HALO} achieves the best accuracy across all settings while using only $86.5\%$ of the budget, whereas non-adaptive baselines consume the full budget with inferior performance, demonstrating that effective supervision depends on adaptive distillation timing and depth rather than additional resource usage. The performance gap becomes more pronounced under challenging environments: compared with the strongest baseline, \textsc{HALO} improves accuracy by about $5$ points in the (H,\,H) regime. Moreover, the increasing advantage over \textsc{Delay-agnostic} under larger delay verifies the importance of accounting for supervision staleness, while the widening gap over \textsc{Fixed-rate} under higher drift highlights the benefit of adaptive burst reactivation. \textsc{Always} further shows that excessive distillation can be harmful when supervision becomes stale. \textsc{HALO} achieves the highest retention among adaptive methods, indicating that the retention-aware utility estimation effectively suppresses detrimental updates. These results confirm that the proposed delay-aware horizon principle translates into robust end-to-end gains, especially under severe delay and workload variation.

\section{Conclusion}
This paper studied long-horizon adaptation of edge LLMs through cloud-assisted on-policy distillation under delayed supervision, evolving workloads, and limited budgets. We formulated cloud--edge collaborative reasoning as an online OPD scheduling problem, where the edge model serves requests locally and selectively acquires token-level guidance from a cloud teacher. We revealed the intrinsic supervision horizon of asynchronous OPD by showing that consecutive distillation steps are limited by diminishing optimization gains, delay-induced staleness, and capability retention costs, leading to a finite delay-dependent optimal burst horizon. Based on these insights, we proposed \textsc{HALO}, an online horizon-aware OPD scheduler that integrates causal utility estimation, hysteretic burst control, and budget-aware resource allocation. We established hard budget feasibility on every sample path, and experiments on real LLM reasoning tasks validated the theoretical findings and demonstrated improved long-term adaptation under constrained cloud supervision.





\appendices

\section{Proof of Lemma~\ref{lem_delay_staleness}}
\begin{proof}
By the definition of staleness and the local Lipschitz condition in \eqref{eq:occupancy-lipschitz},
\begin{align}
s_t &= \operatorname{dist}\left(\mu_{\theta_t,\mathcal D_t},\mu_{\theta_{t+d_t},\mathcal D_{t+d_t}}\right) \nonumber\\
&\leq L_\mu\left\|\theta_{t+d_t}-\theta_t\right\| + L_{\mathcal D}\operatorname{dist}\left(\mathcal D_t,\mathcal D_{t+d_t}\right).
\label{eq:proof-staleness-decomposition}
\end{align}

Applying the triangle inequality and the per-slot evolution bound in Assumption~\ref{ass:bounded-evolution} gives
\begin{align}
\left\|\theta_{t+d_t}-\theta_t\right\| \leq \sum\nolimits_{m=t}^{t+d_t-1}\left\|\theta_{m+1}-\theta_m\right\| \leq d_t u_{\max}.
\label{eq:proof-model-evolution-bound}
\end{align}

Similarly, the triangle inequality for the distribution metric and the bound on workload variation imply
\begin{align} \label{eq:proof-workload-variation-bound}
\!\! \operatorname{dist}(\mathcal D_t,\mathcal D_{t+d_t}) \!\leq\! \sum\nolimits_{m=t}^{t+d_t-1}\operatorname{dist}(\mathcal D_m,\mathcal D_{m+1}) \!\leq\! d_t\delta_{\max}. \!\!
\end{align}

Substituting \eqref{eq:proof-model-evolution-bound} and \eqref{eq:proof-workload-variation-bound} into \eqref{eq:proof-staleness-decomposition}, we obtain $s_t \leq d_t\left(L_\mu u_{\max}+L_{\mathcal D}\delta_{\max}\right) =d_t v_{\mathrm{loc}}$, where the equality follows from the definition of $v_{\mathrm{loc}}$. \end{proof}

\section{Proof of Theorem~\ref{thm_local_horizon}}
\begin{proof}
Under the exponential effectiveness model in \eqref{eq:closed-form-delay-aware-gain}, let $A(\bar d)\triangleq G_0\rho_0\exp(-\alpha\bar d\,v_{\mathrm{loc}})>0$. The marginal utility is $\widetilde\phi_k(\bar d)=A(\bar d)q^{k-1}-C_{\mathrm{loc}}$. Since $0<q<1$, we have $\widetilde\phi_{k+1}(\bar d)-\widetilde\phi_k(\bar d)=A(\bar d)q^{k-1}(q-1)<0$. Thus, the marginal utility is strictly decreasing in $k$ and converges to $-C_{\mathrm{loc}}<0$. First, suppose that $G_1(\bar d)=A(\bar d)>C_{\mathrm{loc}}$. The first marginal utility is positive, so the sequence transitions once from positive to non-positive. Solving the zero-marginal-utility equation for a real-valued index gives
\begin{align}
K_{\mathrm c}^*(\bar d)
&=1+\frac{\log(A(\bar d)/C_{\mathrm{loc}})}{-\log q} \nonumber\\
&=1+\frac{\log(G_0\rho_0/C_{\mathrm{loc}})-\alpha\bar d\,v_{\mathrm{loc}}}{-\log q}>1.
\end{align}
For every positive integer $k$, $\widetilde\phi_k(\bar d)>0 \Longleftrightarrow k<K_{\mathrm c}^*(\bar d)$. Consequently, the largest index with strictly positive marginal utility is $K^*(\bar d)=\left\lceil K_{\mathrm c}^*(\bar d)\right\rceil-1$. By the definition of cumulative utility, $\widetilde{\mathcal G}(K+1;\bar d)-\widetilde{\mathcal G}(K;\bar d)=\widetilde\phi_{K+1}(\bar d)$. If $K_{\mathrm c}^*(\bar d)$ is not an integer, the cumulative utility increases strictly up to $K^*(\bar d)$ and decreases strictly thereafter, making $K^*(\bar d)$ the unique maximizer. If $K_{\mathrm c}^*(\bar d)=m$ is an integer, then $\widetilde\phi_m(\bar d)=0$, and the cumulative utility is maximized at exactly $m-1$ and $m$. The convention of skipping zero-marginal updates selects $K^*(\bar d)=m-1$, which also minimizes invocation cost among the two maximizers because each invocation has positive cost. Finally, suppose that $G_1(\bar d)\leq C_{\mathrm{loc}}$. Then $K_{\mathrm c}^*(\bar d)\leq1$ and $\widetilde\phi_1(\bar d)\leq0$. Strict monotonicity implies that all subsequent marginal utilities are negative. Hence, $K=0$ is the unique maximizer when $G_1(\bar d)<C_{\mathrm{loc}}$, whereas $K=0$ and $K=1$ are the only maximizers when $G_1(\bar d)=C_{\mathrm{loc}}$. Under the same convention, $K^*(\bar d)=0$ in both cases. \end{proof}

\section{Proof of Proposition~\ref{prop_effective_horizon}}
\begin{proof}
Since the burst depth is a nonnegative integer and each invocation incurs the constant cost $\bar c^{\mathrm{dist}}>0$, the feasible set is $K\in\{0,\ldots,K_B\}$, $K_B\triangleq\left\lfloor\frac{B_{\mathrm{burst}}}{\bar c^{\mathrm{dist}}}\right\rfloor$. By Theorem~\ref{thm_local_horizon}, $K^*(\bar d)$ is the smallest unconstrained maximizer, and every marginal utility with index $1\leq k\leq K^*(\bar d)$ is strictly positive. If $K_B\geq K^*(\bar d)$, the smallest unconstrained maximizer remains feasible and is therefore also the smallest budget-feasible maximizer. If $K_B<K^*(\bar d)$, all feasible increments have strictly positive marginal utility, so the cumulative utility is strictly increasing over the feasible set and is uniquely maximized at $K_B$.
Combining the two cases yields \eqref{K_eff}. \end{proof}

\newpage

\bibliographystyle{IEEEtran}
\bibliography{reference}

\end{document}